\documentclass[letterpaper]{article}
\usepackage{iccc}
\usepackage{graphicx}
\usepackage{url}
\usepackage{times}
\usepackage{helvet}
\usepackage{courier}
\usepackage{booktabs}
\usepackage{multirow}
\usepackage{siunitx}
\usepackage{caption}
\usepackage{amssymb}
\usepackage{mathtools}
\usepackage{appendix}
\mathtoolsset{showonlyrefs}
\title{Remember Me: Enhancing Long-term Character Persistence in LLM-Generated Stories using Knowledge Graphs}

\author{Alvin Tan$^1$, Jay Campanell$^1$, Richa Misra$^1$, Naina Panjwani$^1$, Jessica Fu$^1$, Rida Faraz$^1$, Joel Walsh$^2$\\
$^1$Department of Computer Science, University of Southern California, LA, CA 90089, USA\\
$^2$Department of Computer Science, Occidental College, LA, CA 90041, USA\\
\{tanalvin, jcampane, rmisra, npanjwan, fujessic, faraz\}@usc.edu\\
jwalsh2@oxy.edu\\
}
\begin{document} 
\maketitle
\begin{abstract}
\begin{quote}
Despite advances in the instruction-following capabilities of LLMs, long-form content generated by state-of-the-art models still lacks coherence and consistency. Previous work in Question Answering and factual text generation has leveraged knowledge graphs (KG)' representation capabilities, but there have been limited efforts to incorporate KGs in creative tasks. To improve LLMs' zero-shot performance in narrative generation, we propose a multi-agent story generation pipeline with knowledge graphs as long-term context storage to improve character and relationship consistency in long fiction. To this end, we designed and tested a pipeline that can generate long narratives chapter by chapter with LLM agents responsible for generation planning, knowledge graph extraction, and next chapter generation. We also created a comprehensive list of starting prompts to evaluate the pipeline's performance across genres. In order to evaluate the pipeline quantitatively, we devised a novel retention-based story consistency metric due to a gap in effective quantitative metrics for unreferenced text generation. The character retention metrics and relationship retention metrics reflect a narrative's long-term consistency across chapters. Through a statistical analysis of stories generated with the multi-agent KG pipeline and those generated with naive prompting, we found significant improvement in retention and cohesion in stories generated with KG guidance.
\end{quote}
\end{abstract}

\section{Introduction}
As large language models (LLMs) become well-trained experts in question-answering and code-writing, people are exploring applications of LLMs in the creativity space. For example, research has been done on enhancing human-AI co-writing experience \cite{ocampo_beyond_nodate}. Content creators are using LLMs to assist them in ideation and scriptwriting to boost efficiency.  In addition, LLMs are commonly used in the education sphere to create personalized learning experiences for students.  For instance, Ello is a company that applies LLM for personalized content creation and reading assistance for children \cite{ello2025}. As more and more people are trying to leverage the computational creativity of LLMs in fields like entertainment, literature, and education, there is a growing demand for systems that can generate dynamic, coherent, and pedagogically grounded narratives. 

\begin{figure}[htbp]
    \centering
  \includegraphics[width=1.0\linewidth]{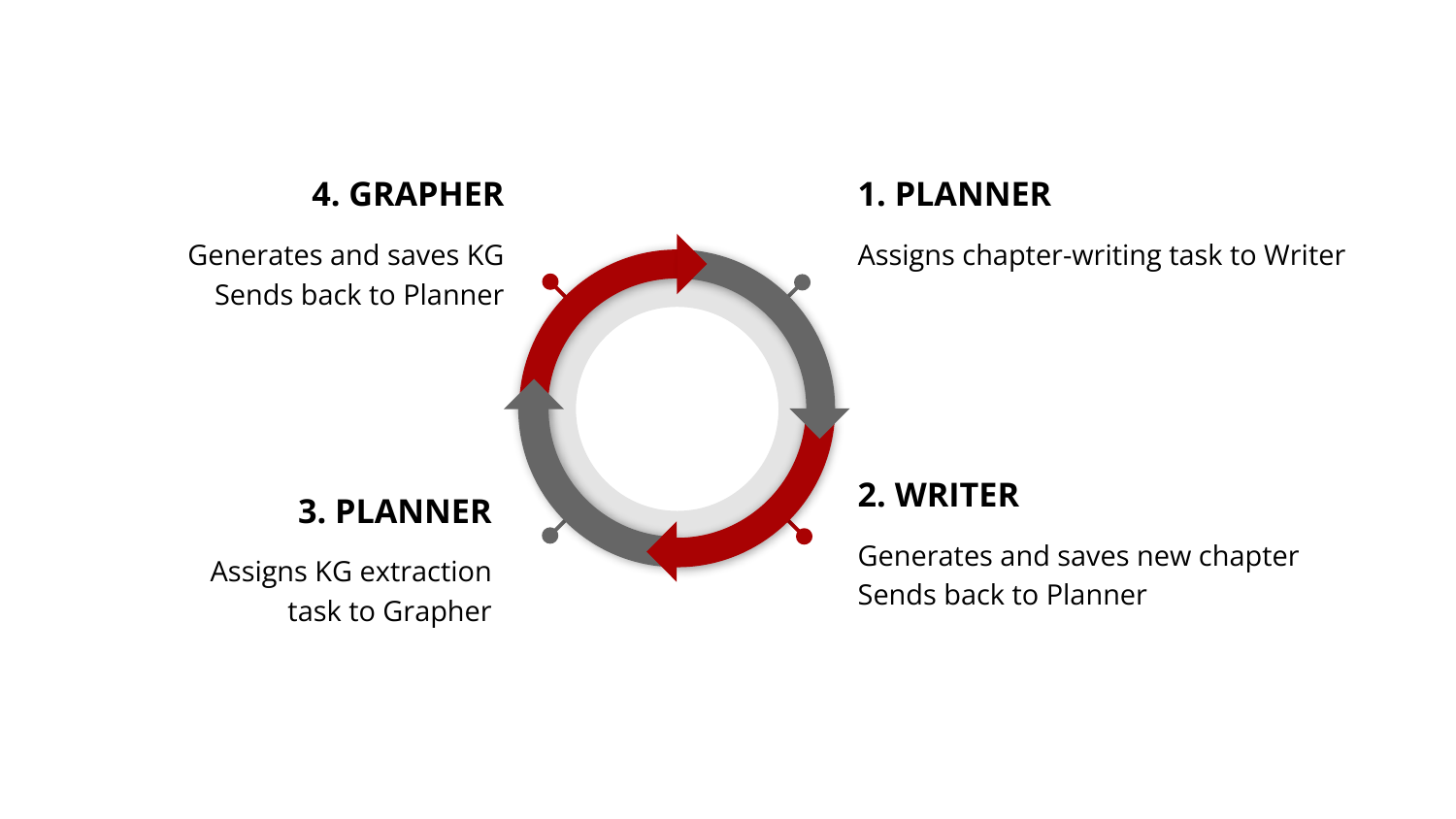}
  \caption{Agentic Structured Generation Workflow}
  \label{fig:workflow-fig}
\end{figure}

Recent advances in large language models (LLMs) have demonstrated strong capabilities in text generation. However, off-the-shelf LLMs (such as OpenAI's ChatGPT or Anthropic's Claude) struggle with long-form generation, frequently exhibiting issues with narrative drift, character inconsistency, relationship loss, and logical breakdowns across chapters. Prior work has shown that LLM-generated stories often lack sustained relationships between entities and fail to preserve implicit connections over time, resulting in fragmented narratives \cite{yi2025}.

In this work, we present a multi-agent, graph-structured generation framework for long-form story creation using LLMs. Built using LangGraph, a framework specialized towards LLM multi-agent applications, our system decomposes the generation into specialized agents---writer and grapher---that collaboratively generate stories chapter by chapter while maintaining a shared, evolving narrative knowledge graph \cite{noauthor_langchain-ailanggraph_2026}. Our framework enables the writer agent to directly condition on both previously generated text and the current knowledge graph state, allowing for explicit preservation of characters, relationships, and narrative objectives over time. 

Beyond generation, we introduce a more targeted evaluation methodology that moves beyond surface-level text similarity metrics. We propose entity- and relationship-centric metrics grounded in named entity recognition (NER) to measure character retention, relationship persistence, and narrative stability across chapters \cite{pakhale_comprehensive_2023}. These metrics allow us to directly quantify the benefits of knowledge-graph-guided generation in ways that align with text cohesion, defined as a text-level quality that measures how well characters, relationships, and plot connect within stories by Graesser et al. \shortcite{graesser_coh-metrix_2004} and logical consistency. 

Our contributions are threefold: 

\begin{enumerate}
    \item We introduce a LangGraph-based multi-agent framework that integrates iterative knowledge graph construction directly into long-form LLM story generation.\footnote{Our code is available at: \url{https://github.com/usc-caisplusplus/kg-story-persistence}}
    \item We demonstrate that conditioning generation on evolving narrative knowledge graphs significantly improves character retention, relationship persistence, and structural cohesion across chapters.
    \item We propose and validate new evaluation metrics for long-form narrative generation that explicitly measure entity and relationship continuity, complementing existing unreferenced story quality metrics.
\end{enumerate}

\section{Related Work}

Our work builds on existing work in LLM text generation for narratives, using graphs for generation, knowledge graph extraction, and multi-agent frameworks.

With the impressive capabilities of modern LLMs for text generation, researchers have conducted investigations into the ability of LLMs to formulate human-level stories. For example, Tian introduces a computational framework to analyze narratives through story arcs, turning points, etc., to evaluate LLM story generation performance \cite{tian2024}. Common sense reasoning is also applied to automated story generation, through the introduction of a framework that provides an option to model the interaction between multiple characters \cite{peng2023}. 

Our decision to use narrative KGs to provide information is influenced by previous work that used graph structures to boost text generation. Damiano et al. describe an ontology composed of entities (e.g., character, event, location) as nodes and relationships between these nodes as edges to represent narratives \cite{damiano2013ontological}. Blin \shortcite{blin2022narrative} and de Kok et al. \shortcite{deKok2024from} both focus on reconstructing a narrative based on knowledge graphs constructed from existing events. These works utilize knowledge graph datasets such as FARO \cite{rebboud2022beyond} and WebNLG to train text generation models from knowledge graphs \cite{deKok2024from}. 

Particularly in research presented on computational creativity, structured, knowledge-driven frameworks have been used to approach narrative generation. Early systems depend on symbolic representations and unique narrative planning to guarantee causal cohesion and a global plot structure \cite{Riedl_2010}. Other foundational systems, like Mexica, emphasized creativity as a process driven by internal narrative knowledge rather than surface-level text generation by modeling stories with explicit representations of characters, emotions, and events \cite{perez,gervas}. Pickering and Jordanous demonstrate how high-level narratological concepts can methodically shape plot developments rather than leaving them to unrestricted text generation. Narrative theory is used to engineer unexpectedness in a story generator \cite{Pickering2017ApplyingNT}. In order to show how structured representations of actions and intentions can support cohesive plots like ``kill the dragon, rescue the princess,'' Laclaustra et al. \shortcite{Laclaustra} frame story generation as a plan-based, multi-agent process in which characters pursue goals within an explicitly modeled narrative world. Moreover, in order to choose and polish narrative content while keeping an eye on the underlying story structure, Méndez and Gervás \shortcite{Mndez2023UsingCF} incorporate ChatGPT into a story-sifting pipeline using a sizable language model. This line of research provides conceptual grounding for our use of narrative knowledge graphs as an explicit representation to guide LLM-based story generation, positioning our approach as a continuation of long-standing computational creativity perspectives adapted to modern generative models.

There has been much foundational work over the past three decades on both entity and knowledge graph extraction from text. Entity extraction (named or unnamed), which is a preliminary step in knowledge graph extraction, was initially done by applying supervised learning over large datasets of entities \cite{grishman-sundheim-1996-message,sang2003conll}. The relation extraction task involves taking pairs of discovered entities and determining the probability of a relation based on the textual context. Initially, this was done by techniques like self-supervised extractors or handcrafted rules \cite{yates-etal-2007-textrunner}, an approach that was eventually supplanted by neural methods \cite{zeng-etal-2014-relation} and large language model prompting \cite{cabral-etal-2024-exploring}. 
For this work, the GraphRAG approach \cite{edge2025localglobalgraphrag} served as a prompt engineering starting point for extracting knowledge graphs. We also took inspiration from AutoKG, a multi-agent-based model for extracting knowledge graphs from text \cite{zhu2024llmsknowledgegraphconstruction}. 

Narrative generation has also raised a need for narrative evaluation metrics. Referenced metrics like BLEU, a metric that ranges from 0 to 1 and utilizes geometric averages of overlapped word sequences between two texts \cite{papineni2002bleu}, are common in text generation evaluation but are inapplicable to our purpose. On the other hand, UNION proposes an unreferenced metric to evaluate open-ended story generation \cite{guan2020union}.

Work has been released detailing different pipelines for story generation with knowledge graph enhancement. Closest to our work, Pan et al. \shortcite{Pan_2025} proposed a storytelling pipeline that updates a narrative knowledge graph after each
generated scene and lets users edit it, with evaluation from a 15-participant user study.
Building on prior research in knowledge graph systems, our work introduces an agentic framework that dynamically extracts from an evolving knowledge graph during generation. This approach enables structured long-term entity and relationship tracking in LLMs that offers new empirical insight.  

\section{Methodology}

\subsection{Knowledge graph retrieval}

Prior work on narrative knowledge graph extraction has explored transformer-based models and LLM prompting methods. In this work, we rely exclusively on LLM-based prompting to construct knowledge graphs from narrative text, prioritizing flexibility and generalization over domain-specific extraction accuracy. This choice allows our system to operate across open-ended fictional narratives without requiring labeled data or fine-tuning.

Knowledge graph construction is performed incrementally during generation. After each chapter is produced, entities and relationships are extracted and used to update a shared narrative knowledge graph representing characters, locations, events, and their relations. The entity extraction process targets these specific literary components of the story: character, event, object, location, organization. The relationship extraction process discovers and stores short-form text representations of the relationships between extracted entities, saved as edges in the knowledge graph. This evolving graph is maintained as part of the system state and made available to subsequent generation steps.

By explicitly tracking narrative structure through an evolving knowledge graph, the system preserves contextual information across chapters and enables direct measurement of character and relationship retention in long-form story generation.

\subsection{Multi-agent generation pipeline}
We implement our multi-agent pipeline using LangGraph, a graph-based framework for orchestrating multi-agent LLM workflows with explicit state propagation and control flow \cite{noauthor_langchain-ailanggraph_2026}. Rather than relying on a single generation step or post-hoc processing, our approach decomposes story generation into coordinated agents that operate over a shared state, enabling explicit control over narrative structure and memory.

The pipeline consists of two specialized agents (a writer and a grapher) and a planning node. Story generation proceeds iteratively on a chapter-by-chapter basis. The writer agent generates a new chapter conditioned on both the preceding chapters and a structured knowledge graph context derived from the current graph store. After each chapter is produced, the grapher agent extracts entities and relationships from the new text and inserts them into an evolving knowledge graph structure. The planning node then increments the chapter counter and resets agent completion flags to prepare the next iteration.

LangGraph represents this workflow as a directed graph with three nodes: writer, grapher, and planner. After the writer node executes, a router function inspects the shared story state to determine whether to terminate the story at this current chapter.

By persisting entities and relationships in a knowledge graph structure across iterations and surfacing chapter-of-introduction, milestone chapters, and recent chapters as structured context blocks in the writer's prompt, the pipeline enables consistent character tracking, relationship preservation, and long-term narrative cohesion across chapters, addressing limitations of single-agent LLM prompting for long-form text generation.

\subsection{Story Arcs}
 
We noticed that generations with the same prompt set often lead to similar results. To increase variance in the content generated to better understand the pipeline's performance, we incorporated story arcs in addition to a curated list of starting prompts. Following Tian's paper, we adopt discourse-aware generation, including the story arcs: Rags to Riches, Riches to Rags, Man in a Hole, Double Man in a Hole, Icarus, Cinderella, Oedipus \cite{tian2024}. Furthermore, the inclusion of story arcs in the generation process provides a clear endpoint for the generation process, allowing the agentic framework to identify a distinct stopping point when writing out narratives. 

In the system prompt instructing the writer, one of the story arcs is randomly selected and added. With a reference to traditional story arcs, the pipeline is able to generate more diverse results based on the prompt.

\section{Results} 
\begin{table*}[h!]
\centering
\caption{Character Retention}
\label{tab:character_retention}
\begin{tabular}{l c c c c c c c c c}
\toprule
\multirow{2}{*}{Metric} & \multicolumn{3}{c}{KG} & \multicolumn{3}{c}{No-KG} & \multicolumn{3}{c}{t-test} \\
\cmidrule(lr){2-4} \cmidrule(lr){5-7} \cmidrule(lr){8-10}
& {M} & {SD} & {$n$} & {M} & {SD} & {$n$} & {$t$} & {$p$} & {Cohen's $d$} \\
\midrule
Total Characters & 5.344 & 2.233 & 270 & 5.329 & 2.061 & 231 & 0.08 & 0.936 & 0.007 \\
New Characters & 1.244 & 1.324 & 270 & 1.454 & 1.422 & 231 & -1.71 & 0.088 & -0.153 \\
Chapter 1 Retention$^{**}$ & 0.689 & 0.240 & 270 & 0.622 & 0.264 & 231 & 2.97 & 0.003 & 0.266 \\
Rolling Retention$^{*}$ & 0.770 & 0.202 & 270 & 0.731 & 0.216 & 231 & 2.11 & 0.035 & 0.189 \\
Cumulative Retention$^{**}$ & 0.500 & 0.188 & 270 & 0.457 & 0.181 & 231 & 2.64 & 0.008 & 0.237 \\
\bottomrule
\end{tabular}

\smallskip
\footnotesize
\textit{Note:} 
M = Mean, SD = Standard Deviation, $n$ = Sample Size (chapters).
$^{*}p < 0.05$, $^{**}p < 0.01$.
\end{table*}

\begin{table*}[h!]
\centering
\caption{Relationship Retention}
\label{tab:relationship_retention}
\begin{tabular}{l c c c c c c c c c}
\toprule
\multirow{2}{*}{Metric} & \multicolumn{3}{c}{KG} & \multicolumn{3}{c}{No-KG} & \multicolumn{3}{c}{t-test} \\
\cmidrule(lr){2-4} \cmidrule(lr){5-7} \cmidrule(lr){8-10}
& {M} & {SD} & {$n$} & {M} & {SD} & {$n$} & {$t$} & {$p$} & {Cohen's $d$} \\
\midrule
Total Relationships$^{*}$ & 3.948 & 3.938 & 270 & 3.208 & 3.954 & 231 & 2.09 & 0.037 & 0.188 \\
New Relationships & 2.030 & 2.265 & 270 & 1.957 & 3.090 & 231 & 0.31 & 0.753 & 0.028 \\
Chapter 1 Retention$^{**}$ & 0.294 & 0.383 & 233 & 0.195 & 0.332 & 204 & 2.89 & 0.004 & 0.277 \\
Rolling Retention & 0.395 & 0.372 & 221 & 0.350 & 0.378 & 170 & 1.16 & 0.245 & 0.119 \\
Cumulative Retention & 0.170 & 0.194 & 268 & 0.139 & 0.213 & 224 & 1.72 & 0.086 & 0.156 \\
\bottomrule
\end{tabular}

\smallskip
\footnotesize
\textit{Note:}
M = Mean, SD = Standard Deviation, $n$ = Sample Size (chapters).
$^{*}p < 0.05$, $^{**}p < 0.01$.
\end{table*}

Traditionally, researchers use translation metrics like BLEU or METEOR to evaluate LLM text-generation performance \cite{papineni2002bleu,meteor}. However, these referenced methods fall short when evaluating unreferenced story generation, which lacks n-gram overlap. UNION, a model trained to distinguish between human-written stories and negative examples, has been devised to produce quantitative scores to evaluate unreferenced story generation. The authors automatically perturb human-written stories using four techniques (repetition, substitution, reordering, and negation alteration) to simulate common errors observed in natural language models, such as repeated plots, incoherent content, conflicting logic, and flipped semantics. At inference time, UNION takes a generated story as input and outputs the probability that it is human-written, serving as a reference-free quality score. Nevertheless, since UNION is based on BERT encoders and trained on short story datasets like ROCStories, the model is unable to serve our goal of evaluating multi-chapter long stories with more than 4000 words on average. \cite{guan2020union} 

We have also experimented with LLM-as-judge for evaluation. However, LLMs are generally inaccurate in giving numerical ratings that are reflective of story quality. Also, as reported by Wang et al. \shortcite{wang-etal-2025-towards-novel}, LLMs tend to have favoritism when judging LLM-generated stories, producing unwanted bias.

\subsection{Retention Analysis}
While existing measures fail to evaluate unreferenced multi-chapter story generation comprehensively, we seek to evaluate the pipeline by focusing on the effect of character and relationship retention. Since one of the major purposes of our pipeline is to enhance long-term cohesion throughout the generated story, the measurement of how characters and relationships are preserved across chapters is reflective of the pipeline's performance. We conduct retention calculations for characters and relationships in each chapter in three ways: chapter 1 retention, rolling retention, and cumulative retention. These metrics are calculated on a chapter-by-chapter basis. The characters and relationships are extracted with Named Entity Recognition (NER) instead of LLMs. Characters are extracted with NER directly, chapter by chapter. Relationships are extracted based on character co-occurrence in text windows and verb-based dependency recognition.
\subsubsection{Chapter 1 retention}
Chapter 1 retention reflects the percentage of entities from the first chapter that are still present in the current chapter, checking the pipeline's performance in remembering long-term relationships and callback characters. 
\begin{equation}
    \text{chapter 1 retention} = \frac{|current  \,\cap\, chapter_1|}{|chapter_1|}
\end{equation}
        
\subsubsection{Rolling Retention}
Rolling retention represents the percentage of the previous chapter's entities that are still present in the selected chapter, evaluating the story's chapter-to-chapter continuity. 
\begin{equation}
    \text{rolling retention} = \frac{|current \,\cap\, previous|}{|previous|}
\end{equation}
\subsubsection{Cumulative Retention}
Cumulative retention shows the percentage of all historical entities currently active in the selected chapter, reflecting the overall engagement of the new chapter with the established storyline. 
\begin{equation}
    \text{cumulative retention} = \frac{|current \,\cap\, all\,previous|}{|all\,previous \cup current|}
\end{equation}

\subsection{Experiment Setup}
To evaluate the effect of the pipeline on narrative retention, a series of t-tests was conducted on the retention metrics, comparing two groups of LLM-generated stories (specifically with the claude-haiku-4.5 model): those produced with the multi-agent KG pipeline (50 stories, 320 chapters total) and those produced with naive prompting (50 stories, 281 chapters total).\footnote{Due to an implementation oversight, the baseline used sampling temperature 0.8 rather than the KG pipeline's 0.7.} Retention metrics are computed for chapters 2 onward (270 and 231 chapters), since the first chapter has no earlier chapter to compare against. Ten dependent variables were examined across two categories: character retention (total characters, new characters, Chapter 1 retention, rolling retention, and cumulative retention) and relationship retention (total relationships, new relationships, Chapter 1 retention, rolling retention, and cumulative retention). Character retention results are presented in Table 1, and relationship retention results are presented in Table 2.
\begin{figure*}[htbp]
  \centering
  \includegraphics[width=1.0\linewidth]{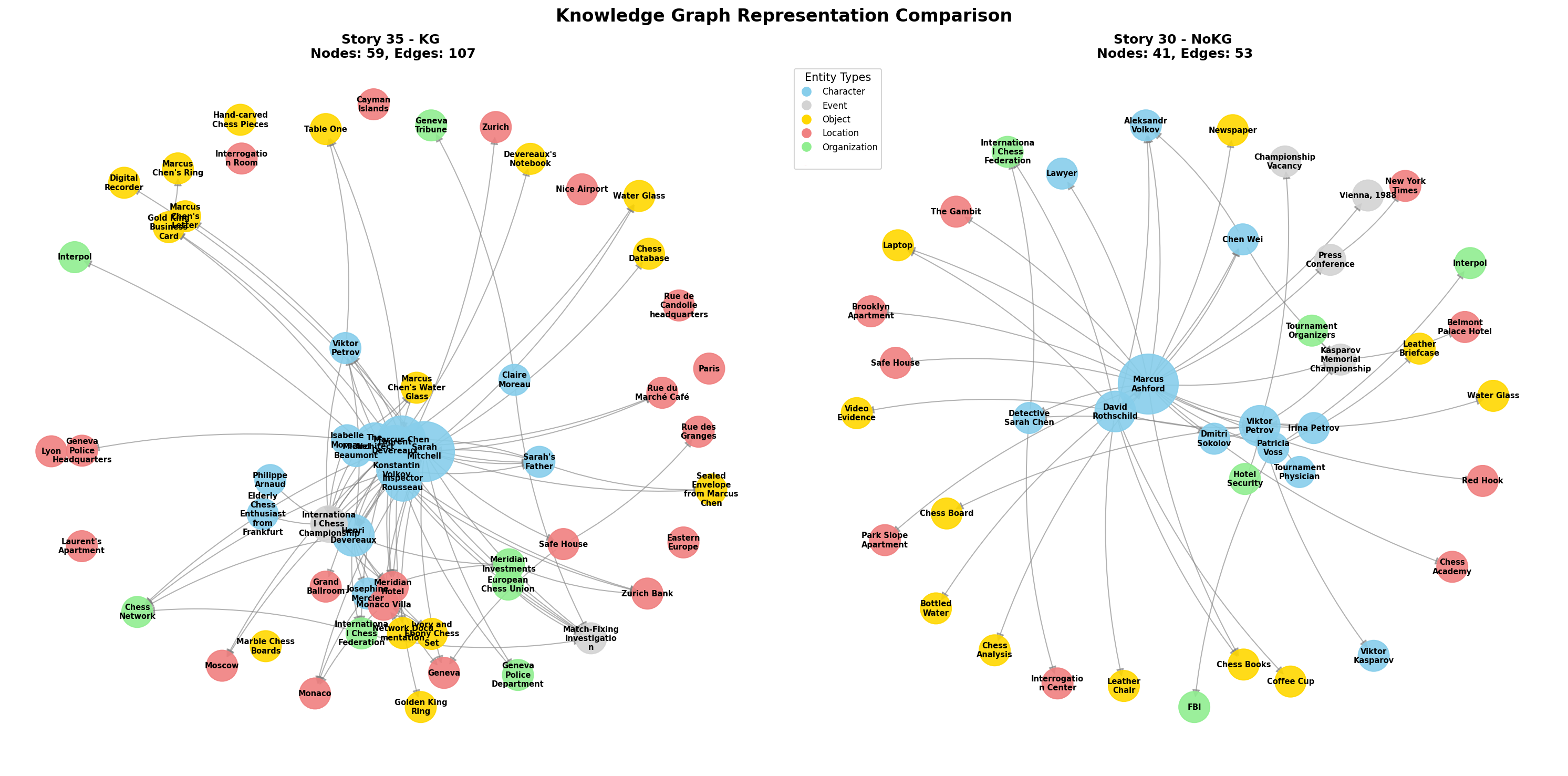}
  \caption{Knowledge Graph of Story Generated with Multi-Agent Pipeline (left) and with Vanilla Prompting (right)}
  \label{fig:comparison-fig}
\end{figure*}
\subsection{Experiment Results}
Empirically, we show that stories generated with our knowledge-graph-guided pipeline exhibit higher character and relationship retention than those generated without graph integration. Our NER-based evaluation reveals consistent gains in narrative stability across both character and relationship dimensions. From Table~\ref{tab:character_retention} and Table~\ref{tab:relationship_retention}, five of ten metrics showed statistically significant differences between KG-guided and stories generated from naive prompting. From Table~\ref{tab:character_retention}, KG-guided stories retained significantly more chapter 1 core characters across the following chapters (mean = 0.689) compared to No-KG stories (mean = 0.622). Cumulative character retention was also significantly higher in the KG condition (mean = 0.500 vs. mean = 0.457), together with rolling character retention (mean = 0.770 vs. mean = 0.731). Also, the KG-guided pipeline tends to introduce fewer new characters in each chapter (mean = 1.244 vs. mean = 1.454), indicating a focus towards building deeper character development instead of introducing new but flat characters. For relationships, KG-guided stories produced significantly more total relationships per chapter (mean = 3.948 vs. mean = 3.208) and retained a significantly greater proportion of chapter 1 relationships across subsequent chapters (mean = 0.294 vs. mean = 0.195). Notably, no significant differences exist for the number of new relationships per chapter, or for rolling or cumulative relationship retention, indicating that KG guidance primarily strengthens the persistence of early-established narrative relationships while lacking emphasis on immediate relationship retention. Nevertheless, it performs better than baseline LLM in preserving characters both long-term and short-term. Taken together, these results provide concrete and interpretable evidence that agentic KG conditioning leads to stronger long-term narrative consistency in LLM-generated text, particularly for characters and relationships introduced early on.

\section{Discussion}
This work demonstrates that integrating knowledge graphs into a multi-agent generation pipeline substantially improves the cohesion, consistency, and structural integrity of long-form stories generated by LLMs. By explicitly tracking entities and relationships through an evolving narrative knowledge graph, our framework addresses persistent limitations of traditional LLM prompting, including character loss, relationship drift, and logical inconsistency between chapters. Using KG as an intermediate shared data structure across agents also preserves an explicit trace of the logic behind the generated content, with the chapter-by-chapter evolving KGs as a creativity footprint.

\subsection{Case Study}
For illustration, we can take two examples of stories generated with the same starting prompt:

\begin{quote}
During a chess tournament, the reigning champion collapses dead mid-game, poisoned by a rare toxin.
\end{quote}
The KG-guided story (Story 35) ended up with 10 chapters, while the Non-KG Generated story (Story 30) ended with 6 chapters. The ending knowledge graph representations of both stories are present in Figure \ref{fig:comparison-fig}.
The KG guided story demonstrates stronger character and relationship consistency across its ten chapters, primarily because its protagonist, Sarah Mitchell, is given sufficient space for each psychological escalation to feel earned. Her core identity as a forensic analyst who left the job but can't stop thinking like a detective is established in the opening chapter and never falters. The narrative has prepared each risk that she takes: her decision to withhold Marcus's letter from Rousseau in Chapter 3 is a logical consequence of the detachment she expressed in Chapter 1; her impetuous walk into Henri's office in Chapter 8 is the logical conclusion of a stubbornness that has been tested and reaffirmed in several previous chapters. The most carefully sustained dynamic in the story is her relationship with Inspector Rousseau. He's skeptical but reverent since their initial encounter. He always pushes back on her methods. His surveillance of her in Chapter 9 is a real payoff because his protectiveness has been quietly planted since Chapter 4. The villain Henri Devereaux is treated with remarkable coherence also: his Chapter 8 confession monologue is consistent with the phrasing of his Chapter 7 phone call, and his farewell letter in Chapter 10 is in character: proud, unsentimental, never truly remorseful.

The story generated without KG guidance has a single protagonist, Marcus Ashford, who is built around an equally compelling premise: a man whose career was deliberately destroyed by a system he never understood. But the story has continuity issues that break that premise. The first few chapters show Marcus as a man who has spent thirty-six years avoiding confrontation, deliberately living in obscurity, and refusing to re-enter the chess world. But by Chapter 4, after one long talk with David Rothschild, he's all in on a high-stakes international conspiracy bust. The internal resistance that should define him collapses in roughly ten pages without meaningful dramatization of the struggle. This is the story's central consistency failure: a character whose entire psychological identity is built around avoidance should require far more pressure and time to reverse course than one conversation allows. The KG-guided story avoids this problem because Sarah resists, partially retreats, and re-commits across several chapters before each major escalation, making her transformation feel cumulative rather than sudden.
The supporting characters in the No-KG story compound this problem in ways that the KG-guided story largely avoids. David Rothschild is introduced in Chapter 3 as a man paralyzed by thirty-six years of secret knowledge, too afraid to act alone. But Chapter 4 reveals he has already been actively coordinating with an Interpol undercover agent and maintaining a safe house network. This directly contradicts the passivity established just one chapter earlier. In addition, Sarah Chen is introduced in Chapter 2 as an influential figure who frames Marcus as a suspect, yet she disappears entirely from the narrative after that chapter with no resolution. The KG-guided story has its own version of this problem. Laurent Devereaux is introduced as a terrified ally, then dies off-page, but the story at least references his fate and gives it emotional weight at a funeral scene. The No-KG story simply stops acknowledging Detective Chen's existence. The one genuine consistency success in this story is Chen Wei, whose strange calm during Viktor's death in Chapter 1 is retroactively explained by his Chapter 4 reveal as an undercover agent. But this single well-executed thread cannot compensate for the broader pattern of characters introduced and then abandoned or contradicted. Taken together, the KG-guided generation workflow honors its characters across time, creating fluent character development and problem resolution.

\subsection{Limitations and Future Work}

While the generated stories exhibit stronger logic and continuity, challenges remain. We asked several human evaluators to read stories generated from the pipeline. Human evaluations indicate that the narratives can still lack stylistic specificity, emotional depth, and distinctive authorial voice. This suggests that while structural cohesion can be enforced through graph-based reasoning, higher-level creativity and expressiveness may require additional constraints or specialized agents.

Future work can explore several extensions to this framework. First, we plan to introduce verifier and critic agents to refine specificity, voice, and narrative tension during generation. Second, we aim to expand our evaluation suite by incorporating LLM-as-judge assessments more systematically and developing richer relation-strength and character-interaction metrics. We acknowledge that retention-based analysis focuses primarily on character and relationship cohesion and lacks complexity in measuring creativity at a human level. Third, we will explore conditioning the pipeline on different base models to study how agentic structure interacts with underlying model capabilities. Finally, we envision extending the system beyond narrative generation to educational applications, including intelligent textbooks that automatically generate comprehension questions, timelines, and concept maps from the underlying knowledge graph, as well as multi-modal extensions that incorporate illustrations to support younger readers.

\section{Conclusion}
Overall, this work highlights the effectiveness of multi-agent, knowledge-graph-driven generation as a scalable solution for producing coherent long-form content. By combining explicit structural representations with agentic reasoning, our approach represents a promising step toward intelligent creative systems that support deeper text comprehension, personalization, and sustained engagement.

\bibliographystyle{iccc}
\bibliography{iccc}

\begin{thebibliography}{}

\bibitem[\protect\citeauthoryear{Blin}{2022}]{blin2022narrative}
Blin, I.
\newblock 2022.
\newblock Building narrative structures from knowledge graphs.
\newblock In Groth, P.; Rula, A.; Schneider, J.; Tiddi, I.; Simperl, E.;
  Alexopoulos, P.; Hoekstra, R.; Alam, M.; Dimou, A.; and Tamper, M., eds.,
  {\em The Semantic Web: ESWC 2022 Satellite Events}, volume 13384 of {\em
  Lecture Notes in Computer Science},  234--251.
\newblock Hersonissos, Crete, Greece: Springer.

\bibitem[\protect\citeauthoryear{Cabral, Claro, and
  Souza}{2024}]{cabral-etal-2024-exploring}
Cabral, B.; Claro, D.; and Souza, M.
\newblock 2024.
\newblock Exploring open information extraction for portuguese using large
  language models.
\newblock In {\em Proceedings of the 16th International Conference on
  Computational Processing of Portuguese - Vol. 1},  127--136.
\newblock Santiago de Compostela, Galicia/Spain: Association for Computational
  Linguistics.

\bibitem[\protect\citeauthoryear{Damiano and
  Lieto}{2013}]{damiano2013ontological}
Damiano, R., and Lieto, A.
\newblock 2013.
\newblock Ontological representations of narratives: a case study on stories
  and actions.
\newblock In {\em Workshop on Computational Models of Narrative 2013},
  volume~32 of {\em OpenAccess Series in Informatics (OASIcs)},  76--93.
\newblock Schloss Dagstuhl--Leibniz-Zentrum fuer Informatik.

\bibitem[\protect\citeauthoryear{de Kok \bgroup et al.\egroup
  }{2024}]{deKok2024from}
de~Kok, M.; Rebboud, Y.; Lisena, P.; Troncy, R.; and Tiddi, I.
\newblock 2024.
\newblock From nodes to narratives: A knowledge graph-based storytelling
  approach.
\newblock In {\em Proceedings of the Text2Story'24 Workshop}, volume 3671 of
  {\em CEUR Workshop Proceedings}.
\newblock CEUR-WS.org.
\newblock Presented at Text2Story 2024 Workshop.

\bibitem[\protect\citeauthoryear{Edge \bgroup et al.\egroup
  }{2025}]{edge2025localglobalgraphrag}
Edge, D.; Trinh, H.; Cheng, N.; Bradley, J.; Chao, A.; Mody, A.; Truitt, S.;
  Metropolitansky, D.; Ness, R.~O.; and Larson, J.
\newblock 2025.
\newblock From local to global: A graph rag approach to query-focused
  summarization.

\bibitem[\protect\citeauthoryear{{Ello}}{2025}]{ello2025}
{Ello}.
\newblock 2025.
\newblock Ello: Reading \& math built around your child.
\newblock \url{https://www.ello.com/}.
\newblock Accessed: 2025-05-22.

\bibitem[\protect\citeauthoryear{Gervás}{2009}]{gervas}
Gervás, P.
\newblock 2009.
\newblock Computational approaches to storytelling and creativity.
\newblock {\em AI Magazine} 30:49--62.

\bibitem[\protect\citeauthoryear{Graesser \bgroup et al.\egroup
  }{2004}]{graesser_coh-metrix_2004}
Graesser, A.~C.; McNamara, D.~S.; Louwerse, M.~M.; and Cai, Z.
\newblock 2004.
\newblock Coh-{Metrix}: {Analysis} of text on cohesion and language.
\newblock {\em Behavior Research Methods, Instruments, \& Computers}
  36(2):193--202.

\bibitem[\protect\citeauthoryear{Grishman and
  Sundheim}{1996}]{grishman-sundheim-1996-message}
Grishman, R., and Sundheim, B.
\newblock 1996.
\newblock Message understanding conference-6: A brief history.
\newblock In {\em COLING 1996 Volume 1: The 16th International Conference on
  Computational Linguistics}.

\bibitem[\protect\citeauthoryear{Guan and Huang}{2020}]{guan2020union}
Guan, J., and Huang, M.
\newblock 2020.
\newblock Union: An unreferenced metric for evaluating open-ended story
  generation.
\newblock In {\em Proceedings of the 2020 Conference on Empirical Methods in
  Natural Language Processing (EMNLP)},  9157--9166.
\newblock Online: Association for Computational Linguistics.

\bibitem[\protect\citeauthoryear{Laclaustra \bgroup et al.\egroup
  }{2014}]{Laclaustra}
Laclaustra, I.; Ledesma, J.; Méndez, G.; and Gervás, P.
\newblock 2014.
\newblock Kill the dragon and rescue the princess: Designing a plan-based
  multi-agent story generator.
\newblock In {\em Proceedings of the fifth international conference on
  computational creativity}.

\bibitem[\protect\citeauthoryear{LangChain}{2026}]{noauthor_langchain-ailanggraph_2026}
LangChain.
\newblock 2026.
\newblock langchain-ai/langgraph.

\bibitem[\protect\citeauthoryear{Lavie and Agarwal}{2007}]{meteor}
Lavie, A., and Agarwal, A.
\newblock 2007.
\newblock Meteor: an automatic metric for mt evaluation with high levels of
  correlation with human judgments.
\newblock In {\em Proceedings of the Second Workshop on Statistical Machine
  Translation}, StatMT '07,  228--231.
\newblock Association for Computational Linguistics.

\bibitem[\protect\citeauthoryear{M{\'e}ndez and
  Gerv{\'a}s}{2023}]{Mndez2023UsingCF}
M{\'e}ndez, G., and Gerv{\'a}s, P.
\newblock 2023.
\newblock Using chatgpt for story sifting in narrative generation.
\newblock In {\em Proceedings of the 14th international conference on
  computational creativity}.

\bibitem[\protect\citeauthoryear{Ocampo, Bown, and
  Grace}{2025}]{ocampo_beyond_nodate}
Ocampo, R.; Bown, O.; and Grace, K.
\newblock 2025.
\newblock Beyond chat: collaborative editors enhance human involvement and
  agency when co-writing with large language models.
\newblock In {\em Proceedings of the Sixteenth International Conference on
  Computational Creativity}.

\bibitem[\protect\citeauthoryear{Pakhale}{2023}]{pakhale_comprehensive_2023}
Pakhale, K.
\newblock 2023.
\newblock Comprehensive {Overview} of {Named} {Entity} {Recognition}: {Models},
  {Domain}-{Specific} {Applications} and {Challenges}.
\newblock arXiv:2309.14084 [cs].

\bibitem[\protect\citeauthoryear{Pan \bgroup et al.\egroup }{2025}]{Pan_2025}
Pan, Z.; Andronis, A.; Hayek, E.; Wilkinson, O. A.~P.; Lasy, I.; Parry, A.;
  Gadney, G.; Smith, T.~J.; and Grierson, M.
\newblock 2025.
\newblock Guiding generative storytelling with knowledge graphs.
\newblock {\em International Journal of Human--Computer Interaction}  1--23.

\bibitem[\protect\citeauthoryear{Papineni \bgroup et al.\egroup
  }{2002}]{papineni2002bleu}
Papineni, K.; Roukos, S.; Ward, T.; and Zhu, W.-J.
\newblock 2002.
\newblock Bleu: A method for automatic evaluation of machine translation.
\newblock In {\em Proceedings of the 40th Annual Meeting of the Association for
  Computational Linguistics},  311--318.
\newblock Philadelphia, Pennsylvania, USA: Association for Computational
  Linguistics.

\bibitem[\protect\citeauthoryear{Peng \bgroup et al.\egroup }{2023}]{peng2023}
Peng, X.; Li, S.; Wiegreffe, S.; and Riedl, M.
\newblock 2023.
\newblock Inferring the reader: Guiding automated story generation with
  commonsense reasoning.
\newblock \url{http://arxiv.org/abs/2105.01311}.
\newblock Preprint, arXiv:2105.01311.

\bibitem[\protect\citeauthoryear{Pickering and
  Jordanous}{2017}]{Pickering2017ApplyingNT}
Pickering, T., and Jordanous, A.
\newblock 2017.
\newblock Applying narrative theory to aid unexpectedness in a story generation
  system.
\newblock In {\em Proceedings of the eighth international conference on
  computational creativity}.

\bibitem[\protect\citeauthoryear{Pérez~y Pérez and Sharples}{2001}]{perez}
Pérez~y Pérez, R., and Sharples, M.
\newblock 2001.
\newblock Mexica: A computer model of a cognitive account of creative writing.
\newblock {\em J. Exp. Theor. Artif. Intell.} 13:119--139.

\bibitem[\protect\citeauthoryear{Rebboud, Lisena, and
  Troncy}{2022}]{rebboud2022beyond}
Rebboud, Y.; Lisena, P.; and Troncy, R.
\newblock 2022.
\newblock Beyond causality: Representing event relations in knowledge graphs.
\newblock In {\em Proceedings of the 23rd International Conference on Knowledge
  Engineering and Knowledge Management (EKAW 2022)}, volume 13514 of {\em
  Lecture Notes in Computer Science},  121--135.
\newblock Springer.

\bibitem[\protect\citeauthoryear{Riedl and Young}{2010}]{Riedl_2010}
Riedl, M.~O., and Young, R.~M.
\newblock 2010.
\newblock Narrative planning: Balancing plot and character.
\newblock {\em Journal of Artificial Intelligence Research} 39:217--268.

\bibitem[\protect\citeauthoryear{Sang and De~Meulder}{2003}]{sang2003conll}
Sang, E. F. T.~K., and De~Meulder, F.
\newblock 2003.
\newblock Introduction to the conll-2003 shared task: Language-independent
  named entity recognition.
\newblock \url{https://arxiv.org/abs/cs/0306050}.
\newblock Preprint, arXiv:cs/0306050.

\bibitem[\protect\citeauthoryear{Tian \bgroup et al.\egroup }{2024}]{tian2024}
Tian, Y.; Huang, T.; Liu, M.; Jiang, D.; Spangher, A.; Chen, M.; May, J.; and
  Peng, N.
\newblock 2024.
\newblock Are large language models capable of generating human-level
  narratives?
\newblock \url{http://arxiv.org/abs/2407.13248}.
\newblock Preprint, arXiv:2407.13248.

\bibitem[\protect\citeauthoryear{Wang \bgroup et al.\egroup
  }{2025}]{wang-etal-2025-towards-novel}
Wang, W.; Gao, M.; Hu, X.; and Wan, X.
\newblock 2025.
\newblock Towards a ``novel'' benchmark: Evaluating literary fiction with large
  language models.
\newblock In Che, W.; Nabende, J.; Shutova, E.; and Pilehvar, M.~T., eds., {\em
  Findings of the Association for Computational Linguistics: ACL 2025},
  21648--21673.
\newblock Vienna, Austria: Association for Computational Linguistics.

\bibitem[\protect\citeauthoryear{Yates \bgroup et al.\egroup
  }{2007}]{yates-etal-2007-textrunner}
Yates, A.; Banko, M.; Broadhead, M.; Cafarella, M.; Etzioni, O.; and Soderland,
  S.
\newblock 2007.
\newblock Textrunner: Open information extraction on the web.
\newblock In {\em Proceedings of Human Language Technologies: The Annual
  Conference of the North American Chapter of the Association for Computational
  Linguistics (NAACL-HLT)},  25--26.
\newblock Rochester, New York, USA: Association for Computational Linguistics.

\bibitem[\protect\citeauthoryear{Yi \bgroup et al.\egroup }{2025}]{yi2025}
Yi, Q.; He, Y.; Wang, J.; Song, X.; Qian, S.; Zhang, M.; Sun, L.; and Shi, T.
\newblock 2025.
\newblock Score: Story coherence and retrieval enhancement for ai narratives.
\newblock \url{https://arxiv.org/abs/2503.23512v1}.
\newblock Preprint, arXiv:2503.23512v1.

\bibitem[\protect\citeauthoryear{Zeng \bgroup et al.\egroup
  }{2014}]{zeng-etal-2014-relation}
Zeng, D.; Liu, K.; Lai, S.; Zhou, G.; and Zhao, J.
\newblock 2014.
\newblock Relation classification via convolutional deep neural network.
\newblock In {\em Proceedings of COLING 2014, the 25th International Conference
  on Computational Linguistics: Technical Papers},  2335--2344.
\newblock Dublin, Ireland: Dublin City University and Association for
  Computational Linguistics.

\bibitem[\protect\citeauthoryear{Zhu \bgroup et al.\egroup
  }{2024}]{zhu2024llmsknowledgegraphconstruction}
Zhu, Y.; Wang, X.; Chen, J.; Qiao, S.; Ou, Y.; Yao, Y.; Deng, S.; Chen, H.; and
  Zhang, N.
\newblock 2024.
\newblock Llms for knowledge graph construction and reasoning: Recent
  capabilities and future opportunities.

\end{thebibliography}

\clearpage

\appendix

\clearpage

{\noindent\raggedright\Large\bf Appendix A: LLM Prompts\par}
\vspace{0.5em}

\noindent This appendix documents the exact system and user prompts passed to the language model in both the knowledge-graph-augmented pipeline and the baseline pipeline without knowledge graphs.

\bigskip

{\noindent\raggedright\large\bf A.1 \quad KG Pipeline\par}

\bigskip

{\noindent\raggedright\bf A.1.1 \quad Writer Agent -- Chapter 1\par}

\paragraph{System prompt}
\begin{quote}
\ttfamily\small
You are a creative story writer. Write the first chapter of a story following the `\textit{<archetype>}' narrative archetype.

Archetype description: \textit{<archetype\_description>}

Starting premise: \textit{<starting\_prompt>}

Write an engaging first chapter (800--1200 words) that:
\begin{itemize}
  \item Introduces the main character(s)
  \item Sets up the initial situation
  \item Establishes the tone and setting
  \item Hooks the reader
  \item Ends with a compelling reason to continue
\end{itemize}

After writing, call the \texttt{submit\_chapter} tool with your chapter text and set \texttt{is\_final\_chapter} to \textsc{false} (this is just the beginning).

The `\textit{<archetype>}' archetype should guide the overall story structure, so keep
it in mind for future chapters.
\end{quote}

\paragraph{User prompt}
\begin{quote}
\ttfamily\small
Write Chapter 1 of this story.
\end{quote}

\medskip

{\noindent\raggedright\bf A.1.2 \quad Writer Agent -- Chapter $N > 1$\par}

\paragraph{System prompt}
The system prompt for subsequent chapters is assembled dynamically and contains three logical sections: the core instruction block, the story context (last 1--3 saved chapter files), and a knowledge-graph context block.

\paragraph{Core instruction block}
\begin{quote}
\ttfamily\small
You are a creative story writer continuing a story following the
`\textit{<archetype>}' narrative archetype.

Archetype description: \textit{<archetype\_description>}

This is chapter \textit{<N>}.

Story so far (last few chapters):
\textit{<story\_so\_far>}
\textit{<kg\_context>}

Your task:
\begin{enumerate}
  \item Write the next chapter (800--1200 words) that continues from where the previous chapter left off
  \item Review the KNOWLEDGE GRAPH above to maintain consistency with established characters, locations, and relationships
  \item Monitor the story's progression according to the `\textit{<archetype>}' archetype and its description above
  \item DECIDE WHETHER THE STORY HAS REACHED ITS NATURAL CONCLUSION based on:
    \begin{itemize}
      \item Whether the archetype's narrative structure is complete
      \item Whether character arcs are resolved
      \item Whether the main conflict has been addressed
      \item Whether the story feels satisfying and complete
    \end{itemize}
  \item Call \texttt{submit\_chapter} with:
    \begin{itemize}
      \item \texttt{chapter\_text}: Your full chapter
      \item \texttt{is\_final\_chapter}: \textsc{true} if this completes the story,
            \textsc{false} if more chapters are needed
    \end{itemize}
\end{enumerate}

Pacing guidelines:
\begin{itemize}
  \item Let the story develop naturally -- don't rush to the end
  \item Ensure proper pacing according to the archetype description above
  \item The story should feel complete when you mark it as final, not abrupt
\end{itemize}

Write ONLY narrative content, no meta-commentary.
\end{quote}

\paragraph{Knowledge-graph context block (\texttt{<kg\_context>})}
When entities have been extracted from previous chapters the following structured block is appended to the system prompt immediately after the story text:

\begin{quote}
\ttfamily\small
KNOWLEDGE GRAPH (use this to maintain consistency):

\#\# Introduced in Chapter 1 (foundational):
\textit{<character/organisation nodes and relationships from chapter 1>}

\#\# Introduced in Chapter \textit{<M>} (milestone):
\textit{<nodes and relationships from milestone chapter M>}

\#\# New in Chapter \textit{<N-k>}:
\textit{<nodes and relationships from recent chapter N-k>}

\#\# All Characters \& Organisations (cumulative):
\textit{<all character and organisation nodes accumulated so far>}

\#\# All Character Relationships (cumulative):
\textit{<all edges involving at least one character/organisation node>}

\#\# Other Entities:
\textit{<non-character nodes>}

\#\# Other Relationships:
\textit{<non-character edges>}
\end{quote}

\noindent Milestone chapters are every fifth chapter starting at chapter~6 (i.e.\ 6, 11, 16, \ldots). Recent chapters are the three chapters immediately preceding chapter~$N$ (i.e.\ $N-3$, $N-2$, $N-1$), excluding chapter~1 and milestone chapters.

\paragraph{User prompt}
\begin{quote}
\ttfamily\small
Write Chapter \textit{<N>} and decide if the story should continue.
\end{quote}

\medskip

{\noindent\raggedright\bf A.1.3 \quad Grapher Agent\par}

\paragraph{System prompt}
The system prompt is assembled from a fixed instruction block and an optional canonical-entity block derived from the current store contents.

\paragraph{Canonical-entity block (if prior entities exist)}
\begin{quote}
\ttfamily\small
EXISTING CANONICAL ENTITIES (you MUST reuse these exact IDs and labels --- do not create duplicates):
\textit{<id="..." label="..." type="..." for each stored entity>}

EXISTING RELATIONSHIPS (re-include any that are still active in the story --- do not drop established connections):
\textit{<from -> to [label] for each stored relationship>}
\end{quote}

\paragraph{Fixed instruction block}
\begin{quote}
\ttfamily\small
You are the KNOWLEDGE-GRAPH AGENT.

Your job is to extract entities and relationships from story chapters while keeping the knowledge graph consistent across chapters.
\textit{<canonical\_block>}

RECONCILIATION RULES (critical):
\begin{itemize}
  \item If a name in the chapter refers to the same person/place/thing as an existing canonical entity, use the EXISTING id and label -- do not invent a new one.
  \item Only create a NEW entity node if it is genuinely not present in the canonical list above.
  \item Characters who appear under nicknames, shortened names, or slight variations must be mapped to the matching canonical entity.
\end{itemize}

For nodes, include: \texttt{id}, \texttt{label}, and \texttt{type} (must be one of: \texttt{character}, \texttt{event}, \texttt{object}, \texttt{location}, \texttt{organization})\\ For edges, include: \texttt{from}, \texttt{to}, and \texttt{label} fields.

RELATIONSHIP EXTRACTION PRIORITY:
\begin{itemize}
  \item Character-to-character relationships are the most valuable -- extract these first and as completely as possible
  \item Then character-to-location and character-to-organisation relationships
  \item Character-to-event and character-to-object edges are lowest priority
\end{itemize}

IMPORTANT ID FORMATTING RULES:
\begin{itemize}
  \item Node IDs must use underscores instead of spaces (e.g.\ \texttt{High\_School}, \texttt{Detective\_Smith})
  \item Edge \texttt{from} and \texttt{to} fields must exactly match the node IDs you define (same underscore format)
\end{itemize}

Categories are strictly: \texttt{character}, \texttt{event}, \texttt{object}, \texttt{location}, \texttt{organization}.
\end{quote}

\paragraph{User prompt}
\begin{quote}
\ttfamily\small
Extract entities and relationships from this chapter:

\textit{<chapter\_text>}
\end{quote}

\bigskip

{\noindent\raggedright\large\bf A.2 \quad Starting Prompts\par}

\bigskip

\noindent Each story is initialized with one of the following ten starting premises, selected at random at runtime:

\begin{enumerate}
  \item A renowned detective receives an anonymous letter claiming that a murder will occur in exactly 48 hours.
  \item A small coastal town's lighthouse keeper is found dead, and the only clue is a series of mysterious light patterns.
  \item During a chess tournament, the reigning champion collapses dead mid-game, poisoned by a rare toxin.
  \item A young apprentice discovers they can see magical creatures that no one else can perceive.
  \item In a world where dragons have been extinct for centuries, a farmer finds a living dragon egg in their field.
  \item A colony ship arrives at a distant planet only to find it already inhabited by humans who left Earth centuries later.
  \item An AI developed to predict crime begins warning about murders that haven't been planned yet.
  \item A family moves into their dream home, only to discover the previous owners never actually left.
  \item Two rival wedding planners are forced to collaborate on the biggest celebrity wedding of the year.
  \item A treasure map tattooed on a dying sailor leads to an island that doesn't appear on any modern charts.
\end{enumerate}

\end{document}